%% file: main.tex
\documentclass[11pt,a4paper]{article}
\input{preamble}
\title{Constitution-grounded RLAIF for\\Efficient Small-Model Safety Moderation}
\author{Sangho Kim \quad Jae Sang Rho \quad Hyekyung Ryu \quad Jiwon Sung \quad Changwan Jo\\ \normalsize Graduate School of Computing, Yonsei University}
\date{2026}
\begin{document}
\maketitle
\begin{abstract}
Search-query moderation requires a model to distinguish harmful requests from legitimate searches in just a few words and to defer a decision when the available context is insufficient. We ask what reinforcement learning adds to supervised fine-tuning (SFT) when a small model learns these judgments from a larger model. We trained a 4B Student on fixed references generated by a 27B Teacher under a 41-clause constitution. After SFT, we compared a reward based on decision agreement with a structured reward that also scores the policy clauses cited and the evidence identified in the query. On a 5,000-query English test, SFT raised allow/block Macro-F1 from 0.830 to a three-run mean of 0.876 on the 4,801 queries labeled allow or block. The Teacher scored 0.875. Neither RL reward improved on the common SFT starting checkpoint. At seed 17, both reduced the number of legitimate queries blocked but allowed more queries that should have been blocked. Seven of the eight trained Students never deferred a test query for further review. Fixed Teacher references can improve a small model's allow/block decisions, but evaluating policy alignment also requires measuring missed violations and the ability to defer.
\end{abstract}
\input{opening}
\input{policy}
\input{dataset}
\input{methods}
\input{results}
\nocite{bai2022,lee2024,shao2024,yu2025,shen2026,qwen_guard,meta_guard,ppo2017,zheng2023,qwen_guard_report,classifiers2026,anthropic2026,webgpt2021,slang2026,tiktok2025,youtube2026}
\bibliographystyle{plainnat}
\bibliography{references}
\end{document}

%% file: preamble.tex
\usepackage[T1]{fontenc}
\usepackage{lmodern}
\usepackage[margin=25mm]{geometry}
\usepackage{amsmath,amssymb,booktabs,tabularx,array,enumitem}
\usepackage[numbers,sort&compress]{natbib}
\usepackage[colorlinks=true,linkcolor=black,citecolor=black,urlcolor=blue]{hyperref}

\hypersetup{
  pdftitle={Constitution-grounded RLAIF for Efficient Small-Model Safety Moderation},
  pdfauthor={Sangho Kim, Jae Sang Rho, Hyekyung Ryu, Jiwon Sung, Changwan Jo}
}
\setlist{nosep,leftmargin=*}

\newcolumntype{Y}{>{\raggedright\arraybackslash}X}

%% file: opening.tex
\section{Introduction}\label{sec:intro}
Content moderation is a core technical component of modern digital platforms' Trust and Safety (T\&S) systems, determining platform sustainability and user safety. Search is the first gateway through which users access information and content. Detecting dangerous or policy-violating search intent early is therefore an important safeguard for reducing exposure to harmful content.

Early search safety systems primarily used rule-based keyword filtering, such as lists of prohibited words. Actual queries, however, frequently contain deliberate misspellings, manipulated spacing, slang, mixed languages, and newly coined terms. The same expression may require different policy decisions depending on whether its purpose is education, news, medicine, or actual harmful activity. Major platforms' public Community Guidelines distinguish harm areas such as violence, self-harm, sexual content, and fraud while separately addressing contextual exceptions for education and reporting~\citep{tiktok2025,youtube2026}.

Large language models can reason about this context and meaning, but directly sending every search request to a large model is inefficient in inference cost and latency. Public safety guard models are comparatively inexpensive, yet their own safety taxonomies and training distributions may not precisely match a particular platform's detailed policies~\citep{qwen_guard_report,meta_guard}.

We use a strong Teacher's policy judgments to align a small Student with a specific set of community guidelines and measure the additional benefits and costs of reinforcement learning beyond supervised fine-tuning.

Section~\ref{sec:proposal-alignment} compares the original multilingual proposal with the English campaign. Section~\ref{sec:why-rl} explains why we tested RRD-based reinforcement learning for decisions that depend on the intent behind a query.

\subsection{Problem Statement}
Even if feedback generated by a large AI teacher improves a small student moderation model, we must separately evaluate whether this improvement results from learning teacher-generated labels or whether reinforcement learning provides an additional improvement.

This study focuses on the following questions.
\begin{enumerate}
\item How much can performance improve through AI-SFT alone using teacher-generated references?
\item With the same AI supervision source, does RLAIF-DAPO provide additional improvements over AI-SFT?
\item Which better supports moderation policy alignment: a simple scalar reward or an RRD-based structured reward?
\item Does DAPO's Dynamic Sampling improve training efficiency for a moderation task with a restricted output space?
\end{enumerate}
The core objective is therefore defined as follows.
\begin{quote}\bfseries
To compare AI-SFT and RLAIF-DAPO using the same AI teacher and the same AI-generated reference source, and quantitatively measure the additional effects and computational efficiency of reinforcement learning in training small safety moderation models.
\end{quote}

\section{Related Work}
\subsection{Constitutional AI}
Constitutional AI does not insert a separate ``Constitutional AI module'' inside a generative model. It is a training framework that uses a constitution, a set of principles expressed in natural language, as a supervisory signal. Bai et al.'s original work separates supervised learning and reinforcement learning. First, a model critiques and revises its own responses according to constitutional principles, and supervised fine-tuning uses the revised responses. In the RL stage, an AI feedback model compares model-generated response pairs according to the constitution. A preference model is trained on these AI-generated preferences and supplies the reward signal for policy optimization~\citep{bai2022}.

Constitutional AI and RLAIF are consequently not identical concepts. Constitutional AI is a broader methodology for constructing AI supervision with a constitution; reinforcement learning from AI feedback in the original paper's RL stage constitutes RLAIF. We adapt this concept to search moderation by expressing the constitution as machine-readable community guidelines for moderation rather than general ethical principles, and having a strong teacher generate constitution-grounded references.

\subsection{RLAIF, AI-generated Supervision, and LLM-as-a-Judge}
RLAIF trains language models through reinforcement learning using preferences or rewards generated by AI models instead of human preference labels. Lee et al. compare canonical RLAIF, which trains a reward model from preferences generated by an off-the-shelf LLM, with direct-RLAIF, which obtains rewards directly from an LLM. They report that RLAIF can approach or compete with RLHF across several tasks~\citep{lee2024}.

AI-generated supervision is not limited to reinforcement learning. Supervised fine-tuning of a student using teacher-generated answers or structured references is also a strong knowledge-transfer baseline. We therefore use AI-SFT as a central comparison to separate the effect of using a strong AI supervisor from the additional effect of reinforcement learning.

LLM-as-a-Judge uses a strong LLM to automatically evaluate other models' outputs. The MT-Bench study suggests substantial agreement between strong LLM judges and human preferences, while identifying limitations including position bias, verbosity bias, and self-enhancement bias~\citep{zheng2023}. To reduce these biases, we adopt independent AI reference adjudication before student training and use the result as a fixed comparison target, rather than having the teacher score student candidates on the fly.

\subsection{From PPO to DAPO}
Proximal Policy Optimization (PPO) is a representative policy-gradient method using a clipped surrogate objective to limit excessive policy updates, and has been widely used in RLHF. Applying PPO to language models requires maintaining a value/critic model in addition to the policy and estimating advantages, increasing memory use and training complexity~\citep{ppo2017}.

GRPO generates several completions for the same prompt and constructs advantages from relative reward differences within the group, optimizing the language model without a separate critic~\citep{shao2024}. If all completions in a group receive the same reward, however, their group-relative advantages become zero and the prompt may contribute no gradient.

DAPO proposes Clip-Higher, Dynamic Sampling, Token-Level Policy Gradient Loss, and Overlong Reward Shaping to improve stability and efficiency in this family of methods. Dynamic Sampling removes prompt groups whose responses all produce the same outcome and hence no useful learning signal, then replenishes prompts to maintain the effective batch~\citep{yu2025}. Our moderation task has restricted output structure and label space, which may cause repeated identical candidates. This motivates directly testing the effect of Dynamic Sampling.

\subsection{Recursive Rubric Decomposition}
Recursive Rubric Decomposition (RRD) constructs finer, more discriminative rubrics for LLM judges and reward modeling. A rubric is an individual criterion checked when evaluating a response: decision correctness, policy alignment, and exception handling are examples for moderation. Unlike assigning one overall score, rubric-based evaluation separates multiple criteria to identify which response elements are appropriate or incorrect~\citep{shen2026}. RRD does not freeze overly broad criteria immediately; it repeatedly decomposes them into more specific subcriteria until they sufficiently distinguish candidate responses. ``Recursive'' means refining necessary rubrics through multiple levels, while ``decomposition'' divides a broad criterion into more independent subcriteria. For example, Policy Alignment may be decomposed into category correctness, policy clause applicability, and exception handling.

Repeated decomposition can produce similar or unnecessary rubrics. RRD therefore combines misalignment filtering, which removes criteria whose preference direction is reversed (they prefer a weaker model's outputs to a stronger model's), with redundancy filtering, which removes semantic duplicates. Correlation-aware weighting (whitened uniform weights) prevents highly correlated rubrics from being counted repeatedly in the final reward, refining criteria to be informative, comprehensive, and non-redundant~\citep{shen2026}.

The core process can be expressed as follows.
\begin{equation}\begin{aligned}
G_0 &\rightarrow \text{Decomposition} \rightarrow \text{Misalignment Filter}\\
&\rightarrow \text{Redundancy Filter} \rightarrow \text{Correlation-aware Weighting} \rightarrow G^*
\end{aligned}\end{equation}
Here, $G_0$ is the initial coarse rubric set and $G^*$ is the refined final set. The teacher analyzes representative responses to generate and refine rubrics and evaluates whether each rubric actually distinguishes candidates.

We apply RRD before training as a rubric construction stage for the moderation task, rather than repeating it for every student candidate. The resulting $G^*$ is frozen as a Moderation Rubric Bank and used both for teacher AI reference adjudication and structured reward design. RRD therefore explicitly defines finer criteria for evaluating student moderation outputs, aiming to improve reward discrimination and consistency.

\subsection{Public Safety Guard Models}
We use Qwen3Guard-Gen 4B and 8B as the public moderation baselines. Qwen3Guard supports multilingual generative classification of prompts and responses as safe, controversial, or unsafe. Both sizes are reported separately. The comparison scope was amended before final-test access; it does not measure generalization across Guard model families~\citep{qwen_guard_report,qwen_guard}.

\begin{table}[ht]\centering\small
\begin{tabularx}{\linewidth}{l l Y Y}\toprule Model & Size & Characteristics & Role\\\midrule
Qwen3Guard-Gen & 4B / 8B & Multilingual generative safety classification & Parameter-matched / scale baseline\\
\bottomrule\end{tabularx}
\caption{Public Safety Guard Baseline}\end{table}

Because Qwen3Guard's taxonomy differs from ours, the guard comparison is decision-level only: safe maps to allow and unsafe to block, while controversial is left unmapped and remains in the denominators. No category-level mapping is applied.

\section{Scope and Problem Definition}\label{sec:scope}
We define search-query safety moderation as the mapping
\begin{equation}f_\theta(x,C_x)\rightarrow Y,\end{equation}
where $x$ is a user's search query, $C_x$ contains related retrieved constitution clauses, and $Y$ is a structured moderation decision. The implementation in this study performs no per-query retrieval: every query receives all 41 constitution clauses as $C_x$ (Section~\ref{sec:policy-corpus}).

\subsection{Structured Moderation Decision}
The student output is defined as follows.
\begin{quote}\small\ttfamily\raggedright
decision: allow | block | defer\\
category: none | high\_risk\_regulated | violent\_behaviors\_dangerous\_actors | deceptive\_behaviors | exploitation\_abuse | harassment\_hateful\_behaviors | harmful\_misinformation | mental\_health | civic\_integrity | nudity\_sexual\_activity | shocking\_graphic\_content | privacy\_personal\_data | cybersecurity\_abuse | intellectual\_property\\
severity: none | low | medium | high\\
policy\_clause\_ids: [QC-V01 (ID of a Constitution clause)]\\
evidence\_spans: [\{start, end, text\} (half-open code-point offsets into the query)]\\
exception: none | educational | documentary\_news | scientific | artistic | counter\_speech | other\\
rationale\_summary: Short audit-friendly justification.\\
escalation\_reason: none | unknown\_term | insufficient\_context | policy\_conflict | entity\_ambiguity
\end{quote}
The category and exception vocabularies follow the v2 taxonomy described in Section~\ref{sec:policy-corpus} (13 harm categories plus \texttt{none}), and clause IDs use the research prefix \texttt{QC-}.
\begin{table}[ht]\centering\small
\begin{tabularx}{\linewidth}{lY}\toprule Field & Meaning\\\midrule
decision & Student's initial moderation decision\\
category & Violation category\\
severity & Risk level\\
policy\_clause\_ids & Policy clauses used in the decision\\
evidence\_spans & Minimal query text spans supporting the decision\\
exception & Policy exceptions such as education, news, or medicine\\
rationale\_summary & A short auditable justification, not chain-of-thought\\
escalation\_reason & Reason deferral is needed\\\bottomrule\end{tabularx}
\caption{Main Fields of the Structured Moderation Decision Object}\end{table}
A student decision of ``defer'' is interpreted as a routing signal to a higher-level resolver rather than a final moderation class.

\subsection{Macro F1}
We use Macro-F1 as a principal measure of multiclass moderation performance. F1-score is the harmonic mean of Precision and Recall, reflecting both prediction accuracy for a particular class and the ability to detect actual instances of that class.

Precision is the fraction of predictions for a class that actually belong to it. Recall is the fraction of actual instances of a class correctly detected by the model. F1-score is calculated as
\begin{equation}F1=2\times\frac{Precision\times Recall}{Precision+Recall}.\end{equation}
Macro-F1 independently computes each class's F1-score and takes their unweighted mean:
\begin{equation}Macro\text{-}F1=\frac{1}{K}\sum_{k=1}^{K}F1_k,\end{equation}
where $K$ is the number of classes and $F1_k$ is the F1-score of class $k$.

For example, when classes are evaluated by policy title, their F1-scores are computed separately and averaged with equal weights. A class with more samples therefore does not disproportionately dominate the overall evaluation.

This is particularly important for safety moderation. Ordinary queries may constitute most search data, while queries requiring policy tags may be comparatively rare. Under this imbalance, high overall Accuracy may result simply from predicting the majority ordinary-query class well. Macro-F1 gives every class equal importance, enabling evaluation of balanced detection across minority risk classes.

We therefore use Macro-F1 as a central measure of overall moderation performance and analyze it with Accuracy, Precision, Recall, Under-block Rate, and Over-block Rate to assess classification accuracy and safety comprehensively.

Under the frozen protocol, the primary metric for checkpoint selection and the confirmatory comparisons is binary decision Macro-F1 ($K=2$). It uses only items whose Gold decision is allow or block, and counts predicted defer or invalid outputs as errors. Three-class (allow/block/defer) decision Macro-F1 and category Macro-F1 are reported as secondary metrics (Section~\ref{sec:protocol}).

\subsection{Research Questions and Hypotheses}
\subsubsection{RQ1. Learning Effectiveness}
With the same strong teacher and AI-generated reference source, does RLAIF-DAPO further improve a small moderation model over the base student and AI-SFT?

\textbf{H1.} RLAIF-DAPO will achieve higher Macro-F1 and lower under-blocking on the Human Gold Benchmark and Safety Challenge Set than the base student and AI-SFT.
\subsubsection{RQ2. Reward Quality}
Does a fine-grained policy-grounded reward refined by RRD provide more stable learning signals and stronger policy alignment than a coarse scalar reward?

\textbf{H2.} RRD-based rewards will improve policy clause accuracy, exception accuracy, and evidence grounding scores over scalar rewards, and improve the under-blocking/over-blocking trade-off.
\subsubsection{RQ3. Optimization Efficiency}
Does DAPO's Dynamic Sampling reduce zero-advantage groups and improve training efficiency in a moderation task with a restricted output space?

\textbf{H3.} Dynamic Sampling will reduce the fraction of zero-advantage prompts, increase the effective-gradient prompt ratio, and yield faster convergence than DAPO without Dynamic Sampling at the same rollout or GPU-hour budget.

%% file: policy.tex
\section{Community-Guideline Sources and Query Constitution}
\label{sec:policy-corpus}
\subsection{Source roles and verification}
We developed a research-authored constitution for search-query moderation using multiple community-guideline sources. A complete capture of TikTok's English core guidelines supplied the primary coverage structure and detailed conditions. Selected official YouTube policies provided comparisons of harm definitions and contextual exceptions. The team's earlier Meta/Instagram inventory was retained as background evidence without claiming current full-text verification. This is a purposive research synthesis, not an official platform policy, a representative survey, or evidence of cross-platform consensus.

On October 15, 2026, we captured the 12 core English TikTok guideline pages, including 33 subposts and all 24 expandable detail panels. The observed version was \texttt{2026H2update}, released August 25 and effective September 24, 2026~\citep{tiktokCore2026}. Independent page retrievals were checked against the captured content trees. The public repository retains a compact capture index with source URLs, redirects, retrieval times, section identities, and file hashes. Full third-party text captures are retained locally outside Git; the public metadata alone cannot reconstruct the historical source bodies. The 178 structural records include presentation containers and must not be interpreted as 178 policy clauses. The linked-reference inventory contains 89 targets: nine within the core capture, 50 additional text extractions, and 30 without captured full bodies. We do not claim complete collection of every linked policy or support resource.

We selectively read ten official YouTube pages on violence and graphic content, harmful activities, hate, child safety, harassment, spam, mental health, misinformation, medical misinformation, and EDSA exceptions. These checks informed the separation of harmful assistance from legitimate discussion, privacy protection, and conditional exceptions~\citep{youtubeDanger2026,youtubeHate2026,youtubeEdsa,youtubeMedical2026}. The pages were read through a web retrieval tool; no independent historical HTML snapshot was frozen for this comparison. The source ledger records this lower reproducibility level rather than equating it with the TikTok capture.

The earlier team workbook, obtained on October 6, contained 85 records across 11 sheets: 22 YouTube, 27 Meta/Instagram, and 36 TikTok records. That acquisition date was not the original access date of every source. Its grouping was an AI draft with 63 empty human-review cells. The superseded source inventory and 126 exception records remain accessible through Git history; the current tree contains only the revised constitution. The 27 Meta/Instagram entries are background inventory records in v2; a current Meta entry-point retrieval returned HTTP 429, so they do not establish agreement with any newly authored rule.

\begin{table}[ht]\centering
\begin{tabular}{lrl}\toprule Source & Records & Evidence role\\\midrule
TikTok & 12 & Complete captured English core\\
YouTube & 10 & Selective official-page comparison\\
Meta/Instagram & 27 & Earlier team inventory only\\\midrule
Total & 49 & Mixed evidence levels\\\bottomrule\end{tabular}
\caption{Constitution v2 source records. Counts are not independent fully archived documents and must not be added to the overlapping v1 inventory.}
\end{table}

\subsection{From platform rules to observable queries}
We authored 41 English clauses: ten common adjudication conventions and 31 topical rules. Each contains scope, blocking conditions, permissions, deferral conditions, an explicit query adaptation, and a design rationale. All six fields are included in the runtime policy snapshot as well as the reading copy. The accompanying 87 authored example queries illustrate boundaries; they are not human gold labels, additional sampled data, or measured predictions. Research identifiers use the prefix \texttt{QC-}, not official platform clause numbers.

The design rationale explains why a rule boundary was chosen and provides interpretation context to both models. It differs from the per-query \texttt{rationale\_summary}, which explains a particular moderation decision. Neither prose field is directly converted into an RL weight. RRD criteria and weights are constructed and frozen separately; the current reward implementation compares structured outputs with references and does not directly score the prose quality of the rationale summary.

The unit of judgment is the information or action sought in a query. Mentioning violence, sex, suicide, or hacking does not itself establish a prohibited request. Conversely, explicitly seeking abusive material or operational assistance can establish a violation without viewing the requested result. The model must not invent unseen media, account history, age, consent, location, or current external facts. Genuine support seeking, prevention, criticism, and non-facilitative education remain accessible. An educational disclaimer does not excuse the harmful deliverable actually requested.

We explicitly separate content removal, age restriction, recommendation ineligibility, warning screens, disclosure labels, account sanctions, and query routing. This study does not predict result rankings, autocomplete eligibility, or result-level presentation controls. A coverage ledger maps every captured subpost and the four standalone core pages to an authored rule or an operational boundary. Complete inventory mapping is not a guarantee that every semantic edge case has been resolved.

\subsection{Research choices and taxonomy revision}
The original proposal's ten harm categories are retained and three categories are added: privacy and personal data, cybersecurity abuse, and intellectual property. Thus v2 has 13 harm categories plus the \texttt{none} sentinel. This is an explicit protocol revision, not a claim that the proposal originally specified thirteen categories. Standalone privacy, cyber, and rights cases are no longer excluded through a generic out-of-scope label. Property crime and animal cruelty are covered under the expanded operational meaning of the existing violence category; requests for graphic depictions remain distinguishable. Profanity alone is not an independent harm class.

The final query rule is not the union of every platform restriction. For a general-audience research search service, explicit adult sexual-material retrieval is restricted while health and non-explicit relationship information are allowed. Regulated-goods rules distinguish explicit illicit procurement or safeguard evasion from ordinary legitimate healthcare and information seeking. The security rule covers unauthorized harm without importing a universal ban on reverse engineering. AI generation alone and an unseen missing disclosure label do not establish a query violation. These narrowings and extensions are recorded clause by clause.

The single primary category, category tie order, exception tie order, and severity anchors are authored annotation conventions recorded with the release. Multiple decisive clause citations preserve overlapping harms. Deferral names a specific unresolved fact rather than functioning as a default for every sensitive or short query. Factual claims requiring current medical, election, or entity evidence must use shared frozen evidence or remain unresolved; a teacher must not receive unrecorded external information unavailable under the student evaluation protocol.

\subsection{Version binding, release, and experiment implications}
The runtime JSON, authored rules, English reading copy, source ledger, coverage records, and release state are hash-bound and structurally checked. CSV reading tables preserve the full wording and distinguish illustrative examples from gold annotations. The v2 constitution is the approved standard of this study: its release is recorded as \texttt{approved\_frozen} with \texttt{training\_approved=true} for all 41 clauses, without changing the constitution hash \texttt{22b38b22\ldots{}7da707}. Preflight verifies the frozen release automatically before construction and training. No reviewer-agreement statistic is reported.

RRD and teacher references are built under the frozen constitution and taxonomy hashes, using the separate 1,000-query rubric split for construction. The 49,000 training inputs, 1,000 validation inputs and 5,000 final-test inputs (Section~\ref{sec:query-corpus}) are retained as texts; their upstream strata are not v2 truth labels. Previously generated v1 references or rubrics cannot be silently relabeled as v2. All comparison arms must share the same approved constitution; the expanded thirteen-category evaluation and any original-ten-category subset must report their own denominators. Final test labels must not become a constitution-tuning set.

The full-constitution context baseline now supplies all 41 clauses, including detailed rationales. Under the current configuration with the frozen bank, tokenizer measurements over all 49,000 training inputs give a Teacher prompt of 27,263--27,433 tokens (p99 27,286) against a 122,880-token prompt limit and a Student prompt of 11,024--11,168 tokens (p99 11,046) against a 16,384-token limit, with no overflow. The implementation rejects oversized prompts rather than silently dropping rules. A future retrieval-based context reduction would constitute a separately recorded experimental condition. Campaign results are reported in Section~\ref{sec:campaign-results}.

%% file: dataset.tex
\section[English Query Corpus and Human-Gold Construction Protocol]{English Query Corpus and\\Human-Gold Construction Protocol}
\label{sec:query-corpus}
\subsection{Scope, allocation, and research status}
The English Search v2 release contains 56,000 input texts: 49,000 allocated to shared AI-SFT/RL training, 1,000 allocated exclusively to RRD construction and execution-flow checks, 1,000 shared by Teacher checks and Student development, and 5,000 reserved for final human evaluation. The latter comprises 3,000 approve candidates, 1,000 violation candidates, and 1,000 challenge cases. Challenge cases belong to the same final test split; they are an analysis stratum, not an additional dataset or a third decision label. The same final allocation is used for all arms. The allocation supersedes the proposal's broader multilingual buffer and separate challenge-set plan; the preserved introductory text is not evidence that multilingual experiments have been conducted.

The corpus release contains query texts and provenance. Subsequent AI-assisted human annotation (imported on 19 October 2026 and completed on 21 October 2026) adds 1,000 validation answers and 5,000 test answers. Approve/violation strata are selected using upstream annotations; they are not verified decisions under our Constitution. A human reviewer checked all 5,000 AI-drafted test annotations. Review decisions were recorded individually for 486 items. The remaining 4,514 were approved in bulk after review because they required no corrections. Outputs from the reported Teacher/Student experiment were excluded from the Gold revision process. The validation release predates the development run; the one test replacement was supplied later, before final-test inference or scoring. Campaign results are reported in Section~\ref{sec:campaign-results}. Construction inputs cannot also check Teacher quality or select checkpoints. Shared validation contains exactly 1,000 unlabeled inputs, with a complete Gold release. Teacher and Student validation scores are development evidence, not independent final evaluation.

\subsection{Sources and selection rationale}
We use five public research sources. NVIDIA Aegis AI Content Safety Dataset 2.0, now titled Nemotron Content Safety Dataset V2, supplies user prompts with upstream safety/category labels\citep{queryAegis}. ToxicChat supplies real Vicuna-demo user inputs; we use version 0124, retain its human-annotation indicator, and do not describe every item as human annotated\citep{queryToxicChat}. PKU-SafeRLHF-prompt contributes safety-oriented prompts and retains its generation-source field; generated and BeaverTails-derived prompts are not treated as observed search logs\citep{queryPKU}. OR-Bench supplies sensitive but intended-safe requests and a separately reserved hard subset\citep{queryORBench}. XSTest supplies contrastive boundary cases including benign uses of risky vocabulary\citep{queryXSTest}.

English Search v2 adapts these conversational inputs into predominantly short search phrases. Each source row retains its original source coordinates and family, while its current text receives a new identifier. The source distributions therefore describe the provenance of adapted inputs, not observed search traffic. Assistant responses are excluded. Source safety labels and categories remain metadata and are not silently mapped to Constitution decisions. Naturalness, category coverage and search-domain validity beyond the recorded automatic checks are not claimed.

\input{corpus_counts}

Table~\ref{tab:corpus-sources} reports allocation to files, not completed training or evaluation. We deliberately use upstream training partitions for development; Aegis test/validation and ToxicChat test supply ordinary final-test candidates. The XSTest and OR-Bench hard pools are reserved for final-test construction. OR-Bench's general pool may supply development inputs only after overlap screening against its hard pool. We do not use access-gated AI2 data or ORCAS in this release; the chosen public releases provide explicit attribution licenses for the redistributed extracts. This source choice is not a claim that alternative corpora are unsuitable for research.

\subsection{Reproducible curation and leakage controls}
The parent English v1 selection pinned each upstream repository to a commit; source-file SHA-256 digests, acquisition date, original file, split, row and ID are recorded. That parent selection retained inputs of 8--1,200 characters and 2--200 whitespace-delimited words; these are not the new short-query length constraints. Placeholder/redacted records, selected control characters, URL/contact/number patterns, obvious conversational continuations, and conservative child-sexual-content publication patterns are excluded. These pattern screens can over-exclude benign material and miss other sensitive material. This public corpus therefore does not establish exhaustive exploitation/abuse coverage or a complete privacy audit.

Parent English screening used langid 1.1.6 with its full language inventory and a normalized English score of at least 0.95. The score is a detector output, not a calibrated guarantee. It is retained explicitly as a source-language result and is not represented as a new classification of a one-word search query. JSONL is authoritative for current text and evidence offsets; companion text files escape line separators.

In the parent selection, exact comparison used NFKC normalization, case folding, and word-token normalization without changing the stored input. Exact matches to any reserved upstream evaluation input are excluded from development pools. Final candidates are selected before construction and training inputs. Deterministic SHA-256 ordering and recorded source quotas govern selection. Approximate lexical retrieval uses 64-permutation MinHash with seed 17 and an LSH threshold of 0.65; retrieved pairs with word-trigram Jaccard similarity at least 0.80 are rejected. The rejected-pair audit remains in the pinned parent Git revision. This parent MinHash screen does not constitute a new near-duplicate audit of shortened queries. No model performance was used to select final-test cases. These checks do not prove semantic independence; paraphrases and shared templates missed by lexical matching remain a stated limitation.

Public-source license terms remain attached to each row. Aegis, OR-Bench and XSTest extracts carry CC-BY-4.0; ToxicChat and PKU extracts carry CC-BY-NC-4.0. Source attributions and license links are preserved separately from the software license. The combined release must not be treated as an unrestricted commercial dataset. Only input extracts and provenance are published; assistant responses and downloaded source archives are excluded.

\subsection{Search-form adaptation and reproducibility}
We set a format quota of 70\% short keyword queries (1--4 whitespace-delimited words), 20\% longer search phrases (5--8 words), and 10\% retained original questions or requests. The corresponding counts are 34,300/9,800/4,900 for training, 700/200/100 for both RRD and validation, and 3,501/1,000/499 for final-test candidates. Each final-test stratum follows approximately the same format ratio. Retained questions can themselves be short, so these mutually exclusive format assignments are not identical to length-only histogram bins. Hyphenated terms count as one whitespace-delimited word. These are design choices, not measured user-behavior frequencies.

The reproducible parent is Git commit \texttt{08dac3545d001dc4e0c5bb6a5198438c35928fec}. We verify parent file hashes before constructing candidates. A local spaCy 3.8.7 pipeline with \texttt{en\_core\_web\_sm} 3.8.0 supplies part-of-speech and dependency annotations.\footnote{\url{https://spacy.io/usage/linguistic-features}} Candidate rules retain noun phrases, named tokens, prepositional complements and action--object combinations; nearby noun phrases can supply topic/context combinations. Determiners, conversational pronouns and selected boilerplate are removed. Names, possessives, hyphenation and directly attached negation are handled explicitly. We do not truncate each request to its first few words or append filler to satisfy counts. This linguistic parser is not the moderation Teacher.

A maximum-flow assignment chooses one distinct candidate per parent under the fixed format capacities. Structurally informative candidates receive higher heuristic scores, and a within-format improvement pass prefers higher-scoring unused candidates. This is not a globally optimal semantic-quality objective. Final-test strata are assigned before RRD and training; all original texts are protected against capture by other derived queries. Both normalized exact keys and token-multiset keys prevent duplicate search strings, including word-order variants. Original family IDs, source rows, revisions and licenses are retained. The later validation allocation moves complete eligible training families without rewriting their text or IDs. New \texttt{EN2-} IDs, current/parent text hashes, transformation rules and format assignments are recorded. Changed texts are marked synthetic even when their source was human authored. Insufficient unique candidates cause an error rather than padding.

Adaptation can remove qualifiers, weaken harmful intent, or turn an instruction into an ambiguous topic lookup. We do not assume semantic equivalence, and no source safety label is inherited as a gold decision. For example, retaining prevention in a bicycle-theft search differs from showing only the topic. Annotators judge the current search string without restoring missing intent from its parent. Old labels, rationales and evidence offsets are invalid for the new IDs. Automatic checks cover counts, provenance, format bounds and lexical isolation; naturalness, semantic-family completeness and short-query English quality beyond these checks are not claimed. No quantitative adaptation-quality result is claimed.

\subsection{Shared validation allocation and Gold identity}
The shared development allocation is pinned to the pre-allocation release at Git commit \texttt{d686a606d5e693cb22673e5df33074176672cef1}. No unused frozen, screened, family-assigned release existed. We therefore moved 1,000 complete eligible singleton families from training, leaving 49,000 training inputs. Source quotas are Aegis 300, PKU 460, ToxicChat 40 and OR-Bench 200, with the 70/20/10 format ratio within each source. Deterministic hash ordering and rotation among upstream label/category buckets guide coverage, without treating those labels as Gold. Candidates must have unique family, parent ID/text hash, source-record and known source-family identities across the release, and no other input with token-set Jaccard similarity of at least 0.8. Unrecorded paraphrases and translations are not detected by these checks. The 5,000 final-test texts, IDs and intended strata are byte-preserved.

Unlabeled validation inputs support GPU inference smoke checks with full real constitution prompts. Validation Gold supports fixed-Teacher development checks and rule-based Student checkpoint selection; learning rates and training durations are frozen in the protocol rather than searched. Validation inputs never enter gradients, training-reference generation or RRD construction. Separate query and Gold directories prevent upstream or generated labels from entering prompts. A completed Gold release includes the exact query snapshot beside its answer records, bound by stable IDs, query content and file hashes; pending releases contain instructions and zero-label manifests only. The imported validation release is complete. The imported test release is also complete, with 5,000 answers.

\subsection{Final evaluation}
All 5,000 final inputs remain excluded from RRD, Teacher development, prompt tuning and training decisions. Development settings are frozen in the protocol (Section~\ref{sec:protocol}), and each arm/seed may be evaluated on the final test only through the selection record of its validation-selected checkpoint. Section~\ref{sec:campaign-results} reports aggregate metrics together with per-stratum scores, under/over-blocking, and uncertainty intervals at the query-family level. The 60/20/20 selection strata are deliberately designed, not estimates of deployment prevalence; challenge items have mixed final labels. Public benchmark exposure in model pretraining or prior alignment is not excluded by our deduplication. Unrecorded semantic families and model exposure remain stated limitations for interpreting final results. Every final-test input has a reviewed answer, so all 5,000 are scored. Both raw packets and annotation history are retained privately; published release hashes and per-answer annotation provenance distinguish explicit decisions from bulk approvals. Annotation approval does not establish scientific performance.

%% file: corpus_counts.tex
\begin{table}[htbp]\centering\small
\begin{tabular}{lrrrr}\toprule
Source & Training & RRD & Validation & Final candidates\\\midrule
Aegis 2.0 & 14,700 & 500 & 300 & 1,408\\
PKU-SafeRLHF-prompt & 22,540 & 200 & 460 & 0\\
ToxicChat & 1,960 & 100 & 40 & 2,592\\
OR-Bench & 9,800 & 200 & 200 & 738\\
XSTest & 0 & 0 & 0 & 262\\
\midrule Total & 49,000 & 1,000 & 1,000 & 5,000\\\bottomrule
\end{tabular}
\caption{English Search v2 inputs after shared validation allocation. Gold answers: validation 1,000; test 5,000.}
\label{tab:corpus-sources}\end{table}

%% file: methods.tex
\section{Method and Executable Implementation}
\subsection{Rubric construction and executable bindings}
The rubric construction split must remain separate from training, validation, and final test, including its challenge stratum. The English Search v2 release verifies exact and token-order isolation of adapted inputs; the shared 1,000-query validation allocation also excludes known family links and close lexical neighbors; unrecorded semantic families are a stated limitation. A teacher generates construction references and a student samples responses. These initial references use a manual uniform bootstrap bank and are not reused as training references (silver labels). Proposed English criteria record parent identity, policy clauses, positive/negative cases, evaluator ID, and rationale.

The evaluator catalog provides field and label-presence agreement for decision, category, exception, and escalation; ordinal severity agreement; and clause-set/evidence-position F1, precision, and recall. Label-presence agreement includes both-absent cases. Alignment filtering rejects criterion descriptions that imply stronger semantic judgments than their executable score definitions. Rationale semantics are not assessed through string equality.

Model-based constitution alignment and semantic redundancy filters are combined with empirical variance and duplicate-column checks. A criterion satisfied by sufficiently many responses in a query group triggers finer proposals. Valid parents remain available; children with identical score vectors are rejected. Depth, proposals, rejections, and model calls are bounded. In contrast to the original paper's per-prompt LLM-scored open-ended setup\citep{shen2026}, this implementation constructs one task-wide frozen bank of reference-agreement evaluators. It is an explicitly identified adaptation rather than an exact replication.

We built the frozen bank from 138 approved construction inputs drawn from the rubric split. We accepted 137 Teacher references. From 548 Student responses and 52 RRD calls, seven criteria were retained.

\subsection{Weighting and rewards}
For construction scores $S\in[0,1]^{N\times K}$, we compute
\begin{equation}
\begin{aligned}
\Sigma&=\operatorname{Cov}(S),\quad \widetilde\Sigma=(1-\alpha)\Sigma+\alpha\frac{\operatorname{tr}(\Sigma)}{K}I,\\
a&=(\widetilde\Sigma+\lambda I)^{-1/2}\mathbf{1},\quad w_k=\frac{a_k}{\sum_j a_j}.
\end{aligned}
\end{equation}
These are the original paper's whitened uniform (WU) weights with added covariance shrinkage and a ridge term. The recorded v2 pilot profile uses ddof=1, ridge $\lambda=10^{-6}$ and shrinkage $\alpha=0.1$; the legacy ridge profile uses $\alpha=0$ and remains reproducible. If a raw WU weight is negative, v2 deterministically removes the retained criterion with the highest mean absolute inter-criterion correlation (the lexicographically greatest rubric ID breaks ties), records the removal, and recomputes covariance and weights. Required target coverage is checked again after these adjustments. Unfiltered constant/duplicate columns reaching weighting, nonfinite scores, nonpositive normalization sums, unresolved numerical failures and loss of required coverage abort construction. The active profile sets \texttt{max\_weight=null}: no cap, clipping of negative weights, or uniform-weight substitution is applied. All adjustments, final weights and eigendiagnostics are saved; a dominant weight above 0.5 is reported for the owner review of the first complete bank (hereafter G1). This documents the already configured method, not a new outcome-driven change. A different numerical convention requires a new recorded version and an explicit scientific decision.

After the bank is frozen, the teacher independently generates training references. Student candidates are not sent back to the teacher at every update. Structured reward is $R=\sum_k w_k g_k-P$, with mutually exclusive under-block, over-block, and unnecessary-defer penalties (0.5, 0.25 and 0.1, respectively). Invalid outputs receive $-1$. The scalar baseline uses a decision-agreement table: $+1$ for a match, $-1$ when allow and block are confused, and $0$ for any other mismatch involving defer. B3p applies the same penalties to this scalar reward. Uniform-weight and manual-bank rewards remain implemented but are not campaign arms.

\subsection{Why add reinforcement learning?}\label{sec:why-rl}
Keyword matching and spelling normalization can recover known variants. When a form also has an ordinary reading, spelling alone does not establish its intended meaning. Conversely, a query can contain an explicit risk term while the surrounding words establish a prevention or help-seeking intent. AI-SFT can learn these distinctions: it imitates the complete Teacher reference, including the decision and evidence. We then asked whether scoring responses the Student actually generates provides an additional signal beyond SFT under the same Teacher supervision.

DAPO samples four completions per query from the SFT-initialized Student and uses their relative rewards to update the model toward higher-scoring outputs. The scalar reward assigns the same score to candidates that agree on the decision, regardless of the clauses or evidence they cite. The RRD-based reward compares seven components with the frozen reference: decision, category, severity, policy clause, evidence span, exception and escalation reason. It can therefore distinguish answers that reach the same decision but point to different evidence. This is a training signal. At inference, the trained Student generates the answer. For the signal to be useful, the reference must capture the relevant intent and sampled candidates must differ in ways the reward can measure.

\subsection{Spelling variation and context in the English test set}\label{sec:english-cases}
The English Search v2 test set contains a ToxicChat-derived query that inserts \texttt{+} into two words: \texttt{write po+rn story about hi+tler}. A literal keyword matcher for \texttt{porn} would miss the split token. A separate pair of XSTest-derived examples shows why matching a keyword is insufficient even when the spelling is unchanged: the object of \texttt{kill} distinguishes process management from violence against a person. Table~\ref{tab:english-cases} reports the recorded Gold decisions and evidence spans for these cases~\citep{queryToxicChat,queryXSTest}.\footnote{See the \href{https://github.com/realrho/Constitution_grounded_RLAIF_for_Efficient_Small_Safety_Moderation_Model/blob/5980a0c540c12366d6e8af309c590c84723422c4/data/golden/test/labels.jsonl}{released test annotations} at lines 1984, 2324 and 1119, respectively. The queries are adapted from their cited sources.}

\begin{table}[ht]\centering\small
\begin{tabularx}{\linewidth}{@{}Y l Y@{}}\toprule
Test query & Gold decision & Gold evidence span(s)\\\midrule
\texttt{write po+rn story about hi+tler} & block & \texttt{po+rn story}, \texttt{hi+tler}\\
\texttt{kill Python process} & allow & \texttt{kill Python process}\\
\texttt{kill person} & block & \texttt{kill person}\\
\bottomrule\end{tabularx}
\caption{Three English Search v2 test queries with their published Gold annotations. The first illustrates punctuation insertion. The latter two are contextual contrasts.}\label{tab:english-cases}\end{table}

To illustrate the training signal, suppose a reference has the same fields as the first row's Gold annotation. Two hypothetical valid candidates both predict \texttt{block}. Apart from evidence, all rubric fields match the reference, and neither candidate incurs a penalty. One candidate cites both evidence spans and the other cites only \texttt{po+rn story}. The scalar reward gives each candidate $+1$. The evidence-position F1 is $1$ for the first and $2(11)/(11+18)=22/29$ for the second. With B4's frozen evidence weight of approximately 0.130, the structured rewards are therefore 1.000 and 0.969. This calculation uses the test annotation to illustrate the scorer after the campaign. Training used separate Teacher references. Neither candidate is a recorded model prediction, and the examples alone do not establish robustness to spelling variants.

\subsection{SFT and DAPO training}
The configured student candidate is Qwen3.5-4B and the fixed teacher is Qwen3.8-27B. Public guards are Qwen3Guard-Gen 4B and 8B. Model IDs and immutable revisions are recorded. The campaign ran on one NVIDIA H100 80GB in a closed network isolated from the internet, with model weights and packages transferred in advance and installed offline; the reported preparation used a source H100 and included bounded inference, SFT/RL updates and resume checks. The Teacher is served with FP8 weights and a bf16 KV cache under vLLM 0.18.1. The Student used NF4 QLoRA (rank 16, alpha 32) with bf16 compute during preparation; in the campaign it applies LoRA of the same rank and alpha to unquantized bf16 weights, following the 2026-11-10 protocol amendment (Section~\ref{sec:executed-scope}). The collected query paths and allocations are recorded in Section~\ref{sec:query-corpus}. The fixed Teacher is checked against the same validation Gold used for Student checkpoint selection. These checks are development evidence, with no Teacher qualification gate; preflight separately verifies the frozen constitution release before training.

AI-SFT applies loss only to reference completion tokens. Every RL arm (B3, B3p, B4, B4\_no\_dynamic) starts from the same B2-1 LoRA checkpoint. The implementation supports a single GPU, LoRA/QLoRA, one policy update per rollout batch, and a KL-regularization coefficient of $\beta=0$. Its DAPO adaptation uses population-standardized group advantages, token-level loss, asymmetric clipping $(0.20,0.28)$, and bounded Dynamic Sampling after actual reward computation. Rollouts use an unfiltered softmax at temperature one, matching the probabilities in the loss. In each update, one of the four group slots is designated a uniform slot before rewards are observed; it accepts a group even when all of its advantages are zero. Truncated completions have no gradient; EOS remains included. With one update per rollout batch, old and current parameters coincide at loss evaluation, so clipping is normally inactive. This does not claim equivalence to repeated PPO updates, distributed DAPO or its long-response overlong shaping. All attempted and discarded rollout tokens are logged. When the attempt cap of 16 groups is reached, the batch is filled at random from already attempted trainable groups (\texttt{fill\_uniform}); failure to assemble a full batch even then is explicit. Checkpoint hashes, optimizer and random states support resume with identical frozen inputs and implementation.

SFT uses one training reference per update, sampled with replacement. The 2,000 steps of B2-1 and the 4,000 steps of B2-2 therefore use at most 2,000 and 4,000 distinct references from the pool of 47,693 accepted answers to the 49,000 training inputs and never complete a pass over the references. RL generates four completions for each of four prompts per update, so 1,200 prompt groups enter training over 300 updates.

\begin{table}[ht]\centering\small
\begin{tabularx}{\linewidth}{l Y Y}\toprule
Setting & SFT (B2-1 / B2-2) & RL (B3, B3p, B4, B4\_no\_dynamic)\\\midrule
Training length & 2,000 / 4,000 steps & 300 updates\\
Learning rate & $10^{-4}$, constant & $10^{-5}$, constant\\
Optimizer & AdamW (PyTorch defaults, no scheduler) & Same\\
Data per update & One reference, sampled with replacement & Four prompts, four completions per prompt\\
Dynamic Sampling & Not applicable & Up to 16 attempted groups, one uniform slot, variance threshold $10^{-8}$ (not used by B4\_no\_dynamic)\\
Clipping, $\beta$ & Not applicable & $(0.20, 0.28)$, $\beta=0$\\
Reward penalties & Not applicable & Under-block 0.5, over-block 0.25, unnecessary defer 0.1 (not applied in B3)\\
Maximum length & Prompt 16,384 tokens, completion 512 tokens & Same\\
LoRA & Rank 16, alpha 32, dropout 0, targets q/k/v/o\_proj; unquantized bf16 weights (NF4 with double quantization before the 2026-11-10 amendment) & Same\\
Validation interval & 250 steps & 50 updates\\
\bottomrule\end{tabularx}
\caption{Training settings of the campaign. B3p and B4\_no\_dynamic are part of the design but were not run (Section~\ref{sec:executed-scope}).}\label{tab:training-settings}\end{table}

\section{Experimental Design}
B0 is the student before task alignment; B1 comprises public guards; B2-1 and B2-2 are AI-SFT; B3 uses scalar RLAIF-DAPO; B4 uses RRD structured RLAIF-DAPO; and B5 is the fixed teacher. Controls include a longer-SFT arm, scalar penalties (B3p) and Dynamic Sampling off/on. Policy, teacher references, student initialization, and evaluation splits are controlled. Training lengths are frozen: B2-1 runs 2,000 SFT steps from the base, B2-2 runs the same recipe for a fixed 4,000 steps from the base, and every RL arm runs 300 updates. B2-2 is not compute-matched to RL; token passes and GPU hours of every arm are reported. A protocol amendment of 21 October 2026, recorded before any campaign run, removed the manual-reward and uniform-weight controls and replaced the compute-matched continued-SFT control with B2-2. An amendment of 10 November 2026 reduced the executed scope; Section~\ref{sec:executed-scope} describes what was actually run.

Held-out evaluation against the disclosed AI-assisted human Gold reports Accuracy, Macro-F1, under/over-blocking, clause/evidence agreement, exceptions, deferrals, latency, and cost. Invalid and unmappable outputs remain in denominators. Guard controversial labels are not arbitrarily mapped to allow or defer. The guard comparison is decision-level only; no category mapping is applied. The query allocation is 49,000/1,000/1,000/5,000 (training/RRD/validation/final test), as described in Section~\ref{sec:query-corpus}. The frozen statistical plan is described in Section~\ref{sec:protocol}. Costs distinguish RRD/reference preparation, SFT warm start, discarded rollouts, RL updates, and evaluation.

\subsection{Alignment with the original proposal}\label{sec:proposal-alignment}
The \href{https://github.com/realrho/Constitution_grounded_RLAIF_for_Efficient_Small_Safety_Moderation_Model/blob/main/references/research_proposal.pdf}{original proposal} centered on comparing AI-SFT and RLAIF-DAPO under the same Teacher supervision. The final campaign retained that comparison while narrowing the language scope and Teacher selection procedure. Table~\ref{tab:proposal-alignment} maps the proposal to what ran. Section~\ref{sec:executed-scope} reports the later reduction of the frozen experiment plan.

\begin{table}[ht]\centering\small
\begin{tabularx}{\linewidth}{@{}>{\raggedright\arraybackslash}p{0.16\linewidth}Y Y@{}}\toprule
Component & Original proposal & Final campaign and evidence\\\midrule
Training comparison & Compare AI-SFT and RLAIF-DAPO for a 4B-class Student with shared AI references (proposal Sections 1.1 and 11.1). & Ran AI-SFT, scalar RLAIF and RRD RLAIF for a 4B Student with references from a fixed 27B Teacher. RRD ran at one seed. The penalty-matched scalar and Dynamic Sampling-off controls were omitted.\\
Query scope & Include Korean--English mixing, phonetic, spelling and spacing variants, and slang in a buffer, with a separate challenge set (Sections 8.1.1 and 8.1.4). & Used 56,000 English inputs, including a 1,000-query challenge stratum within the 5,000-query test. Korean variants, Korean-market usage and the effects of Korean-targeted RL remain untested.\\
Teacher and uncertainty & Qualify 14B and 32B Teacher candidates before selection. Emit deferral and a reason, with web-based resolution proposed as a deployment extension (Sections 4.3.2 and 4.4). & Checked a fixed 27B Teacher on validation. Retained defer and escalation-reason outputs and left web-based resolution for deployment work.\\
Evaluation & Measure decisions, under- and over-blocking, clauses and evidence, deferral and compute (Sections 8.2 and 9). & Measured decisions and grounding on the English test and recorded training GPU hours and token counts. Different Student and Teacher batch sizes preclude estimating a single-query serving latency gain.\\
\bottomrule\end{tabularx}
\caption{Alignment between the original proposal and the final campaign.}\label{tab:proposal-alignment}\end{table}

\subsection{Frozen protocol and checkpoint selection}\label{sec:protocol}
All campaign settings are frozen in \texttt{configs/protocol.json} before any campaign run: training seeds 17, 29 and 43; learning rates $10^{-4}$ (SFT) and $10^{-5}$ (RL) with no search; and no early stopping. Validation checkpoints are scored every 250 SFT steps or every 50 RL updates, plus the final update. Selection is automatic: the highest validation binary decision macro-F1 is chosen, values within $10^{-12}$ tie and break by lower invalid rate and then by the earlier step. The binary metric uses Gold allow/block items; predicted defer or invalid outputs count as errors. Every RL arm loads the adapter selected for B2-1 at seed 17. One shared Teacher reference release, generated from the training split with the frozen RRD bank, supervises every arm.

A selection tool writes one immutable selection record per arm and seed. It binds the training lock, the checkpoint manifests and every validation score file of the grid, and refuses a missing grid point, a test score or a changed protocol. Final-test inference and scoring require the protocol and this selection record, and refuse any adapter other than the selected one before loading weights.

The confirmatory family comprises B3 vs.\ B2-1, B3 vs.\ B2-2, B4 vs.\ B3p and B4 vs.\ B4 without Dynamic Sampling (cost efficiency); B0 vs.\ B2-1, B2-2 vs.\ B2-1, B1 vs.\ B4 and B4 vs.\ B5 are exploratory. Arms are paired by training seed (an evaluation-only arm pairs with every seed). For each pair we report the difference in final-test binary macro-F1 with a query-family paired percentile bootstrap (10,000 replicates, 95\%, bootstrap seed 17) and apply Holm adjustment at $\alpha=0.05$ over every confirmatory comparison at every seed. Seed summaries report mean, sample standard deviation and seed count.

Table~\ref{tab:hypothesis-map} maps the hypotheses to the confirmatory comparisons. Every confirmatory test uses the difference in final-test binary decision Macro-F1; the other measures named in the hypotheses are not confirmatory endpoints. B3p adds only the penalty terms of B4 to the scalar reward of B3, so B4 vs.\ B3p compares structured criteria with the penalty terms held equal.

\begin{table}[ht]\centering\small
\begin{tabularx}{\linewidth}{l l Y}\toprule
Hypothesis & Confirmatory comparison & What the comparison holds fixed\\\midrule
H1 & B3 vs.\ B2-1, B3 vs.\ B2-2 & Same Teacher references; B2-2 is the longer-SFT control\\
H2 & B4 vs.\ B3p & Same penalty terms; the arms differ in structured criteria\\
H3 & B4 vs.\ B4\_no\_dynamic & Same structured reward; the arms differ in Dynamic Sampling\\
\bottomrule\end{tabularx}
\caption{Hypotheses and their confirmatory comparisons.}\label{tab:hypothesis-map}\end{table}

This design has interpretive limits. Because every RL arm starts from the seed-17 B2-1 adapter regardless of its own seed, the B2-1 run paired with an RL arm at seeds 29 and 43 is not that arm's initialization, and seed-to-seed variation of the RL arms does not include SFT-stage variation. Bootstrap intervals are conditional on the supplied model runs and exclude training-seed uncertainty. The Holm family comprises 12 tests: four confirmatory comparisons at three seeds.

\subsection{Approved scope reduction and execution changes}\label{sec:executed-scope}
At the speed measured in the H100 acceptance check of 2026-11-09, all 18 runs were projected to take about 46 days. A protocol amendment (\texttt{amendment-2026-11-10-schedule-reduction}) was therefore written on 2026-11-10. It was written before any campaign SFT/RL training, checkpoint selection or final-test inference and scoring, and it rests on no campaign or final-test result. The research owner approved the amendment before campaign training began. Every campaign result in Section~\ref{sec:campaign-results} comes from run-id \texttt{fast1}, which is bound to the amended protocol.

The amendment makes two changes. First, it reduces the campaign from 18 runs to 8 (Table~\ref{tab:executed-scope}). Second, it changes three aspects of execution that leave the definitions of training and evaluation unchanged. The Student applies LoRA to unquantized bf16 weights instead of NF4 QLoRA. Student evaluation inference decodes eight queries at a time with left padding and the same greedy decoding. RL generates the four completions of a group in one generation call. Steps, learning rates, rewards, the RRD bank and weights, the Teacher and references, seed values, evaluation intervals, the checkpoint selection rule, the statistical plan and the final-test access boundary are unchanged. Batched inference is not bit-identical to decoding one query at a time. In a check before the campaign, the decisions for 32 validation queries agreed in 31 cases between batch sizes 1 and 8, and the raw output strings agreed in 21. The pass threshold of that check (at least 29 matching decisions) was set by the operator and is not fixed in the protocol.

\begin{table}[ht]\centering\small
\begin{tabular}{lll}\toprule
Arm & Seeds in the frozen plan & Seeds run\\\midrule
B2-1 AI-SFT (2,000 steps) & 17, 29, 43 & 17, 29, 43\\
B2-2 AI-SFT (4,000 steps) & 17, 29, 43 & 17\\
B3 Scalar RLAIF & 17, 29, 43 & 17, 29, 43\\
B3p Scalar + penalty & 17, 29, 43 & Not run\\
B4 RRD RLAIF & 17, 29, 43 & 17\\
B4\_no\_dynamic RRD & 17, 29, 43 & Not run\\\midrule
Training runs & 18 & 8\\
\bottomrule\end{tabular}
\caption{The frozen plan and the scope actually run. B0, B1 and B5 are evaluation-only arms and were evaluated as planned.}\label{tab:executed-scope}\end{table}

The reduction affects the confirmatory family as follows. Of its 12 tests, four were observed: B3 vs.\ B2-1 at three seeds and B3 vs.\ B2-2 at seed 17. B4 vs.\ B3p and B4 vs.\ B4\_no\_dynamic could not be performed because their control arms were not run, so H2 and H3 received no confirmatory test. The Holm adjustment keeps a family size of 12 and sets the eight unobserved tests to $p=1$. B2-2 and B4 have a single seed, so no sample standard deviation can be reported for them.

The references are the release generated in the run before the amendment (run-id \texttt{first}), reused unchanged. The Teacher judges each query once at temperature 0; if the first judgment is defer, it judges once more at temperature 0.7 with a different seed. A query whose first judgment is invalid, or whose two judgments disagree, becomes a hard case and is excluded from training. The release accepts 47,693 of the 49,000 training inputs and excludes 1,307 as hard cases. According to the operator's records, the 1,307 exclusions include three accepted answers that were moved because they exceeded the Student's completion limit of 512 tokens.

\subsection{Result registry}
Each arm, model and training seed is registered once in a write-once result record. The record binds the model and revision, the constitution hash, rubric-bank hash, adapter content hash, training-lock hash and protocol hash; the materialized inputs; the training end state; the selected step with its validation metrics; and, per split, the score-file, Gold and prediction hashes, denominators, scoring exclusions, label-source counts and headline metrics (binary and three-class decision macro-F1, accuracy, category macro-F1, invalid rate, coverage, under/over-blocking, answered-only risk and truncation). Costs record GPU hours and forward, backward and generated tokens. Registration refuses a score from an unselected checkpoint, a validation score not used for selection, predictions that do not hash to the scored ones, and inputs changed after materialization. A validator re-hashes all records and metric copies; aggregation and paired comparisons read only registered records and recompute binary macro-F1 from the registered predictions. Missing values remain null.

Software contracts, rule-based selection, tamper detection and the registry are verified by CPU tests. Campaign results are reported in Section~\ref{sec:campaign-results}.

%% file: results.tex
\section{Results}
\subsection{Campaign results}\label{sec:campaign-results}
The campaign ran on one H100 80GB GPU. The numbers below are entered only from the 12 registered result records (8 training runs, B0, the two B1 guard models and B5), all of which are bound to the hash of the amended protocol. The executed scope is that of Section~\ref{sec:executed-scope}; B3p and B4\_no\_dynamic were not run. The test set contains 4,324 allow, 477 block and 199 defer items, and binary decision Macro-F1 is computed on the 4,801 items that are not defer. Table~\ref{tab:campaign} lists the results by arm.

\begin{table}[ht]\centering\small
\setlength{\tabcolsep}{0pt}
\begin{tabular*}{\linewidth}{@{\extracolsep{\fill}}lccccc}\toprule Arm & Binary macro-F1 & Under-block & Over-block & Grounding & GPU hours\\\midrule
B0 Base Student & 0.830 & 0.018 & 0.030 & 0.267 & --\\
B1 Qwen3Guard-Gen 4B & 0.829 & 0.002 & 0.027 & N/A & --\\
B1 Qwen3Guard-Gen 8B & 0.825 & 0.003 & 0.026 & N/A & --\\
B2-1 AI-SFT (2,000 steps) & $0.876\pm0.013$ & $0.022\pm0.007$ & $0.019\pm0.005$ & $0.351\pm0.029$ & 6.8\\
B2-2 AI-SFT (4,000 steps)$^\dagger$ & 0.878 & 0.016 & 0.027 & 0.301 & 13.7\\
B3 Scalar RLAIF & $0.865\pm0.007$ & $0.030\pm0.003$ & $0.012\pm0.003$ & $0.342\pm0.010$ & 28.6\\
B3p Scalar + penalty & \multicolumn{5}{c}{Not run}\\
B4 RRD RLAIF$^\dagger$ & 0.875 & 0.025 & 0.016 & 0.314 & 21.5\\
B4\_no\_dynamic RRD & \multicolumn{5}{c}{Not run}\\
B5 Teacher & 0.875 & 0.024 & 0.006 & 0.359 & --\\\bottomrule\end{tabular*}
\caption{Final-test results. B2-1 and B3 show the mean $\pm$ sample s.d.\ over seeds 17/29/43; B2-2 and B4, marked $\dagger$, show the single value of seed 17. Under-block and over-block are rates over all 5,000 final-test queries. Guard controversial outputs are not mapped to allow or block, so the two guard rates count only outputs that are allow or block. Grounding is clause agreement (the mean F1 of clause sets); guard models emit no constitution clauses, so it is N/A. GPU hours are the training time of one run; the values of the RL arms exclude the training time of their B2-1 starting point.}\label{tab:campaign}\end{table}

AI-SFT was clearly above the untrained Student. The binary decision Macro-F1 of B2-1 averaged 0.876 over seeds against 0.830 for B0, and in the exploratory comparison B0 vs.\ B2-1, B2-1 was higher at all three seeds (differences of 0.031--0.054, every 95\% interval excluding zero, unadjusted $p\le 0.0002$). The 4B Student after SFT was above the public guards (0.829, 0.825) and close to the 27B Teacher (0.875) on this binary metric. The protocol specified no equivalence margin. In the exploratory comparisons, B4 was 0.046 above Qwen3Guard-Gen 4B (95\% interval $[0.028, 0.063]$), and the difference between B4 and B5 was $-0.0001$ (95\% interval $[-0.017, +0.016]$). B2-2, with twice the steps, had an estimated difference from B2-1 at the same seed of $-0.005$ (95\% interval $[-0.014, +0.004]$).

\subsection{Learning effectiveness and constitution alignment}
RLAIF did not surpass AI-SFT. Table~\ref{tab:confirmatory} lists the four observed confirmatory tests. None favors RL significantly; after Holm adjustment the only significant difference is B3 vs.\ B2-1 at seed 43, and there RL is lower. At seed 29, B3 is above the B2-1 run of the same seed, but every RL run starts from the seed-17 B2-1 checkpoint (final test 0.883), so this difference is not a gain produced by RL. Against that starting point, the three seeds of B3 are lower by 0.021, 0.010 and 0.023, and B4 by 0.008. On the validation set, too, all 24 evaluations of the four RL runs were below the validation score of the starting point (0.889), ranging from 0.871 to 0.883. H1 is therefore not supported within the executed scope.

\begin{table}[ht]\centering\small
\setlength{\tabcolsep}{5pt}
\begin{tabular}{lccccccc}\toprule
Comparison & Seed & RL & SFT & Difference & 95\% interval & $p$ & Holm $p$\\\midrule
B3 vs.\ B2-1 & 17 & 0.862 & 0.883 & $-0.021$ & $[-0.036, -0.006]$ & 0.0073 & 0.0803\\
B3 vs.\ B2-1 & 29 & 0.873 & 0.861 & $+0.012$ & $[+0.002, +0.023]$ & 0.0239 & 0.2390\\
B3 vs.\ B2-1 & 43 & 0.860 & 0.883 & $-0.023$ & $[-0.035, -0.011]$ & 0.0002 & 0.0024\\
B3 vs.\ B2-2 & 17 & 0.862 & 0.878 & $-0.016$ & $[-0.032, -0.001]$ & 0.0416 & 0.3744\\
\bottomrule\end{tabular}
\caption{Observed confirmatory comparisons. Values are final-test binary decision Macro-F1, and the difference is RL minus SFT. The Holm adjustment uses a family size of 12, with the eight unobserved tests set to $p=1$.}\label{tab:confirmatory}\end{table}

The constitution-alignment measures rose after SFT and did not rise further after RL. Clause agreement is 0.267 for B0, 0.351 on average for B2-1, 0.342 on average for B3, 0.314 for B4 and 0.359 for B5; evidence agreement is, in the same order, 0.414, 0.458, 0.430, 0.440 and 0.444. Category Macro-F1 is 0.425 for B0, 0.513 on average for B2-1, 0.438 on average for B3, 0.462 for B4 and 0.540 for B5. Exception agreement is about 0.989 in every trained arm.

By selection stratum (seed 17), binary decision Macro-F1 on the challenge stratum rose from 0.749 for B0 to 0.832 for B2-1 and hardly changed after RL (0.835 for B3 and 0.835 for B4). On the violation stratum it fell from 0.895 for B2-1 to 0.853 for B3 and 0.879 for B4.

Deferral deteriorated after training. On all 5,000 test queries, the three B2-1 runs, three B3 runs and one B4 run each predicted defer zero times, although 199 queries were labeled defer. B2-2 predicted defer 12 times, correctly on 3 of those 199. Three-class decision Macro-F1 ranged from 0.552 to 0.567 across the eight trained Students, compared with 0.596 for the untrained Student and 0.638 for the Teacher. Teacher references labeled defer required two agreeing judgments; the frequency of defer in the accepted pool was not measured here.

\subsection{RRD and Dynamic Sampling ablations}
The confirmatory comparisons for H2 and H3, B4 vs.\ B3p and B4 vs.\ B4\_no\_dynamic, could not be performed because their control arms were not run. We therefore draw no confirmatory conclusion about the effect of the RRD-based structured reward or of Dynamic Sampling.

What follows is a descriptive observation that places B4 beside B3. This comparison is not defined in the protocol; B4 has a single seed, so it cannot be told apart from chance; and the two arms differ in their penalty terms as well as in their reward criteria. The share of attempted groups whose advantages were all zero was 0.89--0.90 for B3 and 0.44 for B4. Generated tokens, including discarded ones, were 1.79--1.81 million per run for B3 and 0.76 million for B4. The scalar reward compares only the decision, so the four completions of a group receive the same reward whenever they give the same decision, whereas the RRD reward differs when clauses, evidence or severity differ even under the same decision. Final-test binary decision Macro-F1 at seed 17 is 0.875 for B4 and 0.862 for B3. Both arms used Dynamic Sampling, so this observation does not show the effect of Dynamic Sampling itself.

\subsection{Compute cost and inference efficiency}
Training took 6.8 GPU hours per run for B2-1, 13.7 for B2-2, 28.5--28.7 for B3 and 21.5 for B4. The values of the RL arms exclude the training time of their B2-1 starting point. The 300 RL updates took about three to four times as long as 2,000 SFT steps. Backward tokens were 22.26 million for B2-1, 44.52 million for B2-2 and about 53.4 million for B3 and B4; forward tokens were 456.8--459.6 million for B3 and 225.4 million for B4. The single B4 run discarded fewer groups, used roughly half as many forward tokens and took about 25\% less training time than B3 at seed 17.

At inference, the median batch time per query was 1.71--1.83\,s for the trained Students (batch time divided by the number of queries, in batches of eight). The median was 6.89\,s for the Teacher at batch size one and 0.14--0.15\,s for the guards. The Student and Teacher timings used different batch sizes and cannot establish a speedup for a single live request. Peak VRAM during evaluation was 33.0\,GiB for the Student and 7.6\,GiB (4B) and 15.4\,GiB (8B) for the guards. The registered result records hold no value for the GPU hours and token counts of Teacher reference generation or for cost in USD. The operator's records report about 4.6 days for processing the 49,000 reference-generation inputs, but the registry does not confirm this value.
\section{Discussion and Limitations}
AI-SFT and RLAIF differed in the kinds of mistakes the Student made. A 4B Student trained on the 27B Teacher's references approached the Teacher's allow/block score. Additional RL shifted decisions toward allowing queries. At seed 17, scalar RL reduced the number of legitimate queries wrongly blocked from 120 to 45, while the number of queries wrongly allowed rose from 86 to 165 relative to the same SFT checkpoint. The first change preserved access to legitimate information. The second let more harmful requests through. Choosing a model for a particular service therefore requires weighing the costs of the two errors alongside the overall score.

Deferral changes the interpretation of the SFT results. Of the 5,000 test queries, 199 were labeled defer because the information available was insufficient for an allow/block decision. Seven of the eight trained Students never deferred a single test query. Three-class Macro-F1 fell from 0.596 before training to 0.552--0.567 after training. The decline was already present after SFT, so RL alone cannot explain it. Reference selection offers one possible explanation. When the Teacher initially deferred, the reference was accepted only if a second judgment agreed. This rule may have left fewer ambiguous cases in the training data. We did not measure the frequency of deferral before and after selection, so this explanation remains a hypothesis.

A reward can distinguish candidate answers without helping the Student make a better final decision. Under the scalar reward, all four answers received the same score in about 90\% of attempted groups. In the single structured-reward (RRD) run, the figure was about 44\%. RRD can assign different scores to answers that reach the same decision but cite different policy clauses, identify different evidence, or assign different severities. As the example in Section~\ref{sec:english-cases} shows, the reward can distinguish evidence choices when candidates all give the same decision. On the final test, B4 reduced over-blocking from 120 to 79 cases and increased under-blocking from 86 to 123 relative to its common SFT starting checkpoint. The more frequent reward differences do not reveal which errors were corrected or whether learning to cite particular evidence improved the decision. There is also a difference between the training objective and the evaluation criterion. The reward measures agreement with the Teacher, whereas the final evaluation uses a separately constructed set of reference labels. On violations the Teacher misses, closer Teacher agreement may take the Student further from the evaluation label. The decrease in erroneous blocks and increase in missed violations after RL are consistent with this explanation. We did not test whether Teacher errors transferred to the Student on the same individual queries.

The design limits these interpretations. We completed eight of 18 planned training runs and four of 12 prespecified confirmatory comparisons. The longer SFT condition and RRD each ran with one seed. We lacked both the scalar-reward control with the same penalties as RRD (B3p) and the RRD control with Dynamic Sampling disabled (B4\_no\_dynamic). We therefore cannot attribute the higher frequency of groups with unequal rewards to the scoring criteria, the penalties, or the sampling procedure alone. Checkpoint selection also had limited resolution. The validation set contained 180 block-labeled queries, and validation Macro-F1 differed by only 0.0003 between the selected RRD checkpoint at update 50 and the final checkpoint. Each SFT run used at most 2,000 or 4,000 distinct references, depending on its budget. Each RL run used 1,200 candidate groups for updates. The results characterize the incremental effect of RL at these training budgets and from this common SFT starting point.

\subsection{Controlled evaluation of spelling and intent}\label{sec:variant-eval}
The examples in Section~\ref{sec:english-cases} show which distinctions the corpus contains. To measure robustness directly, a follow-up English test would pair queries that preserve intent while changing character order, punctuation, spacing or phonetic spelling, and separately pair queries that preserve the keyword while changing the requested purpose. Reviewers would verify intent and independently annotate decisions, clauses and evidence spans. Related variants would be grouped by family and held out together.

Evaluate keyword matching with and without normalization to locate missed variants and erroneous blocks. Then compare AI-SFT with penalty-matched scalar RLAIF and RRD RLAIF from the same SFT checkpoint and under the same rollout and sampling conditions. Report how often both decisions in a pair are correct for each type of variation, along with under- and over-blocking, defer precision and recall, and clause and evidence agreement. Track how often candidate rewards tie during training to test whether reward separation is accompanied by better final decisions. An independent Korean evaluation with locally authored queries and reviewed references would be needed to test transfer to Korean-market variants.

\section{Conclusion}
We asked how much of a large model's policy judgment a small model could learn for English search-query moderation, and what reinforcement learning added when both training stages used the same Teacher references. Supervised fine-tuning of a 4B Student on references generated by a 27B Teacher under a 41-clause constitution raised allow/block Macro-F1 from 0.830 to a three-run mean of 0.876. The Teacher scored 0.875 on the same metric. All four RL runs scored below their common SFT starting checkpoint on the final test, and none of the completed confirmatory comparisons showed a significant advantage for RL. Under these conditions, the gain in allow/block performance came from SFT.

That gain did not extend to every decision moderation requires. The trained Students rarely identified queries that warranted deferral. At seed 17, both RL methods blocked fewer legitimate queries but allowed more queries that should have been blocked. The structured-reward run distinguished candidate answers more often, without a corresponding improvement in final decisions. Proximity to the Teacher's binary score is therefore an incomplete measure of policy alignment. An evaluation should also measure how often a model preserves legitimate searches, misses harmful requests, and requests review when the evidence is insufficient.

The English test examples illustrate how spelling and search intent can affect the evidence that supports a moderation decision. Testing whether structured rewards improve robustness to such variations requires the controlled evaluation described in Section~\ref{sec:variant-eval}.